\documentclass{article}

\usepackage{microtype}
\usepackage{graphicx}
\usepackage{booktabs}
\usepackage{amsmath}
\usepackage{amssymb}
\usepackage{hyperref}

\usepackage[preprint]{icml2027}
\usepackage{iftex}
\ifXeTeX
  \usepackage{fontspec}
\fi
\hypersetup{
  pdftitle={Unlocking Precomputation for Temporal Link Prediction},
  pdfsubject={Preprint}
}

\newcommand{\figwide}[4]{%
  \begin{figure*}[t]
    \centering
    \includegraphics[width=#1\textwidth]{figs/#2.pdf}
    \caption{#3}
    \label{#4}
  \end{figure*}%
}
\newcommand{\figone}[4]{%
  \begin{figure}[t]
    \centering
    \includegraphics[width=#1\linewidth]{figs/#2.pdf}
    \caption{#3}
    \label{#4}
  \end{figure}%
}

\icmltitlerunning{\smash{Unlocking Precomputation for Temporal Link Prediction}}

\begin{document}

\twocolumn[
  \icmltitle{Unlocking Precomputation for Temporal Link Prediction}

  \begin{icmlauthorlist}
    \icmlauthor{Xiaoteng Fan}{henu}
    \icmlauthor{Meng Liu}{henu}
  \end{icmlauthorlist}

  \icmlaffiliation{henu}{School of Artificial Intelligence, Henan University, Zhengzhou, Henan, China}
  \icmlcorrespondingauthor{Meng Liu}{mengliuedu@163.com}

  \icmlkeywords{Temporal Graph Learning, Temporal Link Prediction, Precomputation, Gradient Boosted Trees}

  \vskip 0.3in
]

\printAffiliationsAndNotice{}

\begin{abstract}
A temporal graph model can retrieve a node's past interactions once and still spend most of its training time processing them repeatedly. We ask which comparisons between a query and its history can be computed once before fitting a predictor. LightTGL constructs node activity, pair history, indirect links, and attribute matches in chronological order and scores the full feature set with a boosted tree. Although expanding the feature set improves average ranking, it also reverses a fraction of correct decisions. We therefore pair the detailed tree with a second predictor operating on a compact 122-column subset, and add lightweight neural branches to match candidates against recent interactions and neighbor attributes. Across 14 graphs, the two base predictors alone achieve a mean inductive average precision (AP) of 89.22\%. The complete model reaches 89.68\%, outperforming the best external baseline on each graph by 2.79 percentage points on average (leading on all 14 graphs inductively and 13 of 14 transductively). Most of the gain from learned matching concentrates on three attribute-rich graphs, whereas across all four graphs without node attributes it adds 0.000 inductive AP, showing that purely structural evidence is largely precomputable. Running the two CPU base learners and two GPU matching branches in parallel yields a theoretical minimum critical-path time of 216.12 seconds median (216.67 seconds mean) per graph---a $77.99\times$ aggregate reduction relative to archived DyGFormer runs (even though our total includes feature construction, both test evaluations, and branches that validation ultimately discards), while the full-serial stage sum gives an upper bound of 255.03 seconds median (287.59 seconds mean).
\end{abstract}

\section{Introduction}
Suppose a viewer has just watched several films. To rank a new film, a system might ask how often other viewers watched it after the same films. That answer depends only on the viewing history available at the time of the query and remains unchanged across training epochs. Whether a particular film in that history reveals what this viewer wants next is a different question whose answer evolves as the model learns.

Many temporal graph predictors perform both kinds of comparison inside a trainable model by updating event memories, aggregating neighborhoods, or encoding sequences of recent events \citep{kumar2019jodie,rossi2020tgn,luo2022nat,yu2023dygformer}. While caching retrieved events eliminates repeated lookup overhead, it leaves most of the neural computation on those events unchanged: in a five-pass experiment with DyGFormer on three graphs, caching padded histories reduced wall time by only 1.2--4.2\% (Section~\ref{sec:reuse}). This observation motivates moving the fixed comparisons themselves out of the training loop.

A straightforward approach is to compute as many relational features as possible and pass them all to a lightweight predictor. However, our experiments reveal a subtle trade-off: when we expand the input of a boosted tree, it ranks more positive examples ahead of negatives overall, yet reverses previously correct orderings on 2.68\% of all positive--negative pairs in the inductive test batches. Dropping the added features would discard new correct decisions, so we instead let two predictors learn from complementary views of the same history.

LightTGL first computes a base score from a detailed view and a compact subset, and then learns two targeted comparisons that fixed summaries may miss. One asks whether the candidate fits the source's recent preferences, while the other examines how the attributes of nearby nodes alter the match. We evaluate the contribution of these learned branches separately from the value of supplying precomputed attribute statistics to the base predictors.

Our study makes three contributions. First, we identify four families of comparisons that can be reused across fitting iterations and measure what each contributes alone and alongside the others. Second, we track individual candidate pairs as features are added, then cross input size with predictor type to verify whether a compact second view preserves useful decisions. Third, we measure where learned matching improves upon precomputed statistics, account for its full runtime cost even when validation rejects its predictions, and distill a practical criterion: a comparison is worth precomputing when it stays invariant as the learner updates its parameters, whereas fine-grained conditioning over high-dimensional attributes remains where learned matching pays off.

\section{Reusable Comparisons in Temporal Graphs}\label{sec:reuse}
\paragraph{A query and its history.}
At time $t$, a source $u$ is paired with a candidate target $v$, and the goal is to rank a target that actually interacts with $u$ above sampled alternatives. Let $\mathcal H_c$ denote the real events available before the feedback cutoff $c\leq t$, where each event records a source, a target, a timestamp, and any interaction attributes. Both the positive and the negative candidate share the same cutoff; attributes of the queried event itself are unavailable, and sampled negatives never update the history.

\paragraph{What caching saves.}
We compared five training passes of DyGFormer with and without caching the padded input histories. The original and cached runs took 68.13 and 66.50 seconds on DBLP, 75.33 and 72.18 on Cora, and 76.63 and 75.73 on Brain, while preparing the cache took less than 0.05 seconds per graph. Even with direct access to the sequences, the model still processes them through its current parameters on every pass. This controlled check isolates a limitation of input caching in one implementation and motivates asking which functions of those sequences can also be stored.

\paragraph{From event sequences to relations.}
A memory of past edges can answer whether a pair has interacted before \citep{poursafaei2022edgebank}, and a neighborhood dictionary can identify common neighbors \citep{luo2022nat}. When two targets rarely appear with the same source simultaneously but frequently occur in succession, the order in which sources visit them supplies an additional signal that we can count directly. Although pooling transitions loses the identities of the sources that produced them, a learned comparison can recover that detail when neighbor attributes matter.

Recent architectures already simplify temporal modeling along two complementary directions. One line replaces heavy recurrent or message-passing stacks with lightweight mixing or direct history matching, as in GraphMixer \citep{cong2023graphmixer}, FreeDyG \citep{tian2024freedyg}, and CRAFT \citep{yi2025craft}. A second line exposes explicit pairwise or multi-hop structural summaries---such as projected temporal walk matrices \citep{lu2024tpnet}, temporal common-neighbor dictionaries \citep{zhang2025tncn}, and dictionary-based multimodal features \citep{liu2026modaltgl}. Yet these models still couple history encoding with parameter updates on every epoch. Fitting separate parameters on each graph, we ask how far a shared set of precomputed comparisons can go before training begins, and where learning from individual neighbors still pays off.

\section{LightTGL}
\figwide{.88}{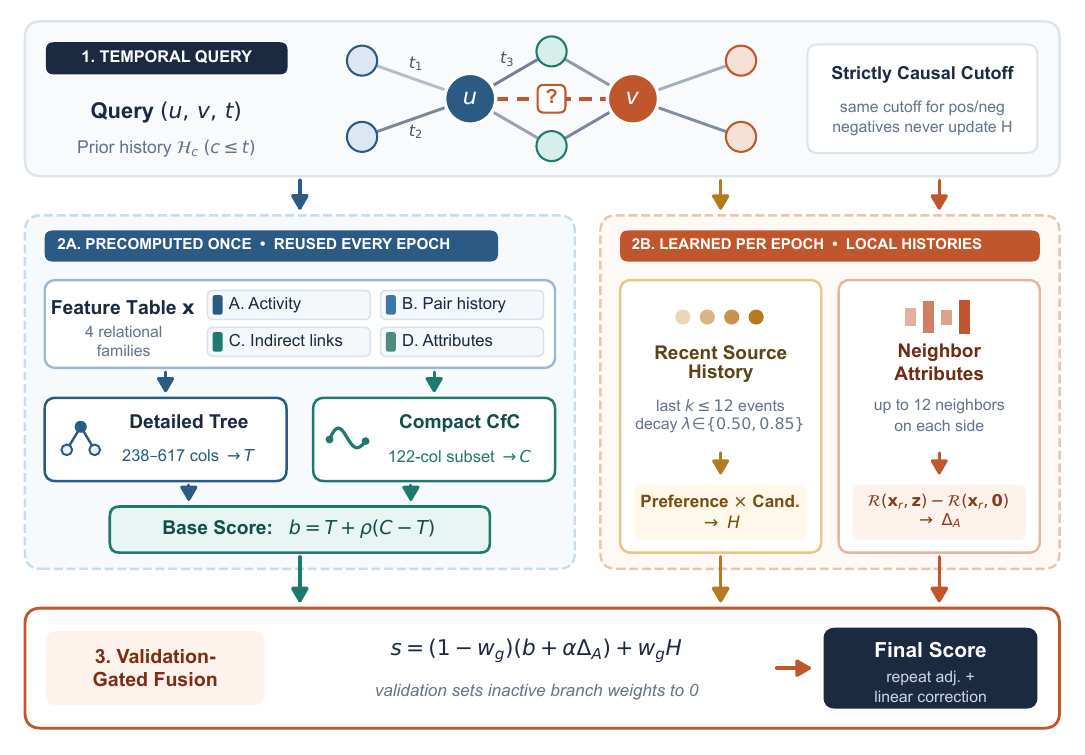}{LightTGL computes one set of candidate features and supplies a compact subset to the second predictor (left). The right branch learns two additional comparisons from short raw histories, and validation determines which scores enter the final prediction.}{fig:model}
Figure~\ref{fig:model} separates the workflow into base prediction and learned enhancement. For a fixed training query, both base predictors read the same precomputed row, whereas the two matching networks retain access to short histories whose representations adapt during training.

\subsection{Comparisons Computed Before Fitting}
For each query $(u,v,t)$, we construct a feature vector $\mathbf{x}$ from $\mathcal H_c$ by scanning events in chronological order and emitting features before admitting the next block of feedback. The resulting features fall into four families grouped by the relational evidence they capture, with temporal recency entering multiple families.

\paragraph{A. Node activity.}
Distinguishing whether a node is consistently active or only recently active helps gauge its likelihood of interacting next. For each node we separate source and target roles, recording recent counts, elapsed time since the last interaction, and cumulative activity so that a node going quiet after a burst is distinguished from one remaining active, while missing intervals are marked separately from measured zeros.

\paragraph{B. Pair history.}
Prior interactions between the same two nodes provide strong repeat-interaction cues. We record directed interaction counts in both directions, elapsed time since earlier contacts, and the fraction of each node's activity involving the other, separating repeated contact with a quiet node from one among many contacts with a popular target.

\paragraph{C. Indirect links.}
When $u$ and $v$ have never interacted directly, intermediate nodes can still connect their histories through two-hop paths $u\to j\to v$ or through shared targets $j$ that both nodes have recently contacted. Formally, let $o_{ij}$ and $a_{ij}$ count outgoing and incoming interactions with $j$ among the 32 most recent records of $i$; we summarize these two pathways as
\begin{equation}
 P(u,v)=\sum_j o_{uj}a_{vj},\qquad Q(u,v)=\sum_j o_{uj}o_{vj}.
\end{equation}
Because neither sum enforces a temporal ordering between the two edges, we capture order separately: within each source's history we count successive targets, pool counts for the same ordered pair across sources, and also count targets that co-occur closely regardless of order. These summaries allow the recent targets of $u$ to inform $v$ even without a direct link.

\paragraph{D. Attribute matches.}
Two nodes may share no neighbors and still interact with similar people or items. We compare available attributes against summaries of past events and partners: for a learned compatibility function $\mathcal B$, one summary averages $\mathcal B(u,j)$ over recent partners $j$ of $v$, while the reverse evaluates recent partners of $u$ against $v$. We fit attribute maps on visible training data, emitting each training segment's features before incorporating its labels for label-dependent statistics so that once fitted, these comparisons are reused alongside the structural counts.

\subsection{Learning from Two Views}
Expanding the precomputed feature table improves overall ranking, yet it also reverses a fraction of previously correct pairwise orderings. To keep broader relational signals without discarding those simpler decisions, LightTGL pairs two predictors over nested views of the same precomputed row.

The detailed vector contains 238--617 columns depending on available attributes, and a LightGBM predictor \citep{ke2017lightgbm} learns combinations over all columns to return a score $T$. A second predictor reads a compact 122-column subset of the same row (per-family column counts are listed in Appendix~\ref{app:components}), retaining summary measures such as transition probabilities while omitting many individual attribute coordinates so that a separate fit can score pairs without relying on those extra coordinates.

Rather than fitting a second tree on the compact view, we pair the axis-aligned splits of LightGBM with a small closed-form continuous-time network (CfC) \citep{hasani2022cfc} that smoothly interpolates continuous features and elapsed-time signals, providing complementary inductive bias. The CfC projects standardized features together with missing-value indicators and applies two weight-shared updates starting from a zero state, where a gate driven by elapsed time since each node's last activity interpolates between two proposed states. Both updates operate on the same query row, so compute does not grow with history length.

To combine the detailed score $T$ and compact score $C$ into a single base score, we choose a scalar weight $\rho\in[0,1]$ on validation data and compute
\begin{equation}
 b=T+\rho(C-T).
\end{equation}
The same $\rho$ applies to all candidates in a run and can reduce to either predictor alone when validation prefers it.

\subsection{Learning Additional Matches}
Precomputed counts and pooled attribute averages compress a node's history into fixed scalars, which can obscure which specific recent partners or neighbor attributes drove a match. LightTGL therefore adds two lightweight trainable branches that inspect short raw histories directly.

\paragraph{Recent source-preference matching.}
Because the single most recent partner may reflect only a short-lived interest, several earlier contacts provide a steadier estimate of source preference. For the source's last $k\leq12$ interactions, let $\mathbf{e}_i$ concatenate the partner and event attributes, with $i=0$ denoting the most recent. We compute two exponentially decayed summaries as
\begin{equation}
 \mathbf{h}_{\lambda}=\frac{\sum_{i=0}^{k-1}\lambda^i\mathbf{e}_i}
 {\sum_{i=0}^{k-1}\lambda^i},\qquad \lambda\in\{0.50,0.85\},\quad k>0 .
\end{equation}
A learned gate uses the projected summaries and elapsed time since the last interaction to mix them (yielding zero for an empty history). A small network then scores this preference vector together with the candidate representation, their elementwise product, and the age, span, and size of the history to produce $H$, with candidates in the same query sharing the source summary.

\paragraph{Neighbor-attribute matching.}
Averaging over all neighbors can obscure a strong match with one specific neighbor. When node attributes are available, we retain up to 12 recent neighbors on each side and apply two gated updates conditioned on the other node's attributes to produce a neighbor-attribute matching representation $\mathbf{z}$, which is passed alongside compact comparison features $\mathbf{x}_r$ into a scoring head $\mathcal R$. To isolate only the net increment contributed by $\mathbf{z}$ without double-counting the base attribute statistics in $\mathbf{x}_r$, we evaluate $\mathcal R$ once with $\mathbf{z}$ and once with $\mathbf{z}$ zeroed out, taking their difference as
\begin{equation}
 \Delta_A=\mathcal R(\mathbf{x}_{r},\mathbf{z})-\mathcal R(\mathbf{x}_{r},\mathbf{0}).
\end{equation}

\paragraph{Combining the scores.}
Because the source and candidate can each either have a history or lack one, these four cases define a group $g$. Even two nodes that have never interacted directly can both have extensive histories, so we assign a group weight $w_g$ to the preference score and a scalar coefficient $\alpha$ to the attribute delta, formulated as
\begin{equation}
 s=(1-w_g)(b+\alpha\Delta_A)+w_g H .
\end{equation}
We select weights on validation data and set an inactive contribution's weight to zero, then adjust for repeated interactions and apply a small linear correction using the signed contributions to the score (Appendix~\ref{app:selection}). All scores remain fixed functions of the available history prior to testing.

\subsection{Cost of Reuse}
\figwide{.95}{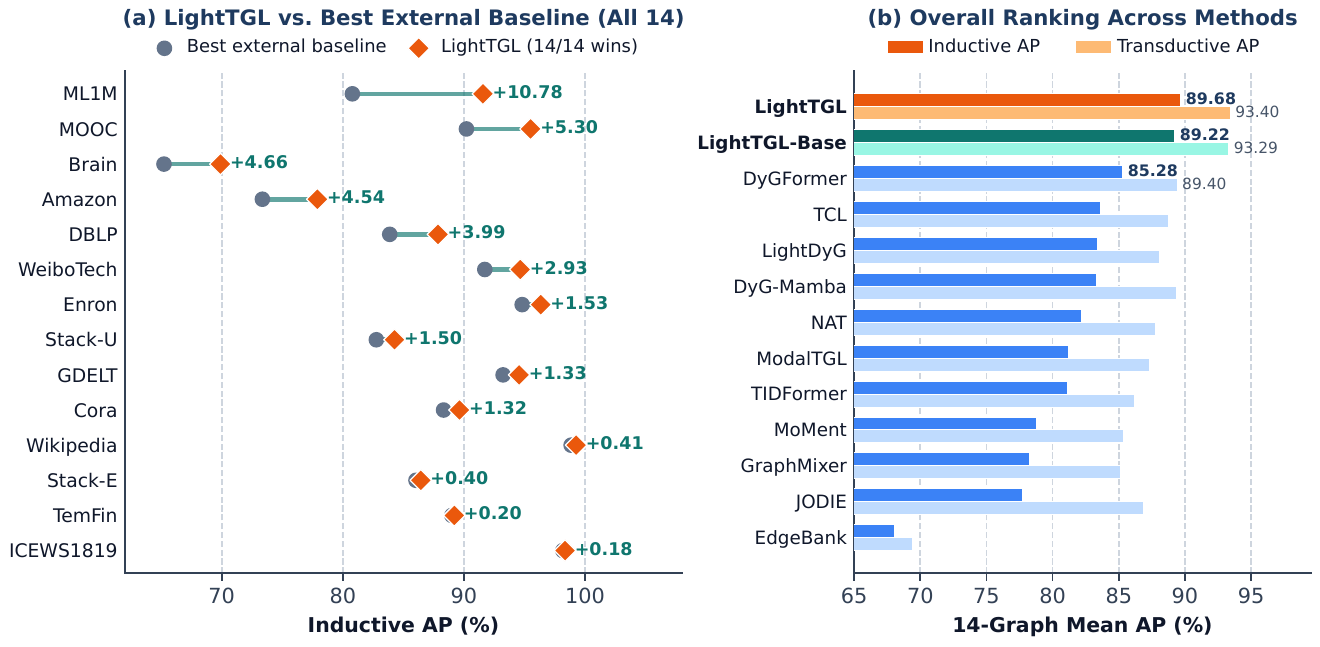}{Main performance panorama across all 14 graphs. (a) Inductive AP of LightTGL versus the best external baseline on each graph, sorted by gain (14/14 wins). (b) 14-graph mean inductive and transductive AP across all full-coverage methods.}{fig:panorama}
For $N$ fixed training candidates and $d$ features, storing dense rows requires $O(Nd)$ values, and the compact view selects columns without a second graph traversal. If constructing all rows costs $F$, reusing them over $L$ passes avoids $(L-1)F$ of repeated construction relative to rebuilding those same rows on every pass. Tree fitting, neural updates, and matrix reads still take time, and new candidates or future events require fresh comparisons; we therefore include construction and both test passes in our cost accounting.

\section{Predictive Performance and Computation}
We first examine whether precomputed comparisons support strong accuracy across diverse graphs and where the runtime goes, before dissecting feature families, dual-view reversals, and learned matching.

\subsection{Evaluation Protocol}
We train separately on 14 graphs spanning ratings, reviews, courses, neuroimaging, finance, citations, online communities, and event streams: ML1M, Amazon, and MOOC \citep{harper,liu2026modaltgl,kumar2019jodie}; Brain \citep{liu2026modaltgl}; TemFin \citep{temfin}; Cora, DBLP, Wikipedia, Enron, WeiboTech \citep{gdgb}, and the two Stack communities; plus GDELT and ICEWS1819. Following the temporal split and node-masking protocol of DTGB \citep{zhang2024dtgb}, each seed runs one training pass for two evaluations: the inductive set contains test events involving a node masked during training, while the transductive set covers the entire test period, including those events.

Events are split chronologically into 70\% training, 15\% validation, and 15\% testing. We sample nodes active in the latter two periods, mask 10\% of the node population, and remove training events involving them. Training negatives are drawn from visible training targets, whereas evaluation can include unseen targets, with one fixed negative per positive query. Training and validation read history before the start of windows of 256 and 32 queries, respectively, keeping timestamp ties together; at test time, history ends strictly before the query timestamp so a previously masked node can accumulate history during evaluation.

We compute average precision (AP) and ROC-AUC over chronological groups of 32 positive--negative pairs, average group scores, and report percentages over three seeds weighting all graphs equally. Hyperparameters and combination weights are selected on masked-node validation and reused unchanged for both test evaluations. Because model development used these graphs, the three seeds measure sensitivity to resampling within the benchmark rather than out-of-benchmark generalization.

  \begin{table*}[t]
    \caption{Inductive AP (\%). External baselines are ordered chronologically by publication year; bold and underline mark the best and second-best entries in each column. Eight graphs illustrate different component effects, and the last column averages all 14 graphs. Stack-E and Stack-U denote Stack\_elec and Stack\_ubuntu. Base uses both predictors before matching or correction. TCSD has no Cora result.}
    \label{tab:main}
    \begin{center}\small
\setlength{\tabcolsep}{2.5pt}\begin{tabular*}{\linewidth}{@{\extracolsep{\fill}}lrrrrrrrrr@{}}\toprule
Method & ML1M & MOOC & Amazon & Brain & DBLP & Cora & Stack-E & Stack-U & All 14\\\midrule
JODIE & 70.81 & 77.98 & 70.79 & 62.24 & 67.33 & 67.56 & 70.62 & 68.80 & 77.70\\
TCL & 73.11 & 83.02 & 68.33 & 64.58 & 74.64 & \underline{88.32} & 84.65 & \underline{82.77} & 83.62\\
EdgeBank & 50.00 & 67.88 & 50.00 & 54.44 & 72.05 & 50.00 & 54.91 & 55.83 & 68.07\\
NAT & 74.16 & 84.80 & 68.00 & 60.64 & 83.87 & 80.57 & 67.87 & 70.78 & 82.15\\
DyGFormer & 71.04 & 87.70 & 68.57 & 65.23 & 82.29 & 86.56 & \underline{86.04} & 82.63 & 85.28\\
GraphMixer & 65.97 & 82.64 & 68.66 & 56.52 & 62.67 & 83.04 & 74.90 & 73.90 & 78.23\\
DyG-Mamba & 62.03 & 89.13 & 73.36 & 64.75 & 82.17 & 83.49 & 74.92 & 74.19 & 83.33\\
LightDyG & 75.22 & 84.08 & 71.04 & 59.24 & 81.52 & 68.80 & 85.39 & 80.09 & 83.38\\
TIDFormer & 77.77 & 90.21 & 67.92 & 61.45 & 82.01 & 64.81 & 77.80 & 68.04 & 81.11\\
ModalTGL & 80.79 & 86.38 & 69.97 & 59.62 & 82.44 & 69.10 & 65.66 & 67.85 & 81.21\\
MoMent & 65.80 & 84.12 & 68.35 & 51.22 & 61.04 & 75.00 & 79.23 & 75.25 & 78.81\\
TCSD & 71.08 & 83.64 & 64.23 & 55.18 & 81.26 & --- & 77.27 & 77.28 & ---\\
\midrule
Base & \textbf{91.57} & \underline{95.46} & \textbf{77.90} & \textbf{69.89} & \textbf{88.01} & 87.31 & 84.31 & 82.37 & \underline{89.22}\\
\textbf{LightTGL} & \textbf{91.57} & \textbf{95.51} & \textbf{77.90} & \textbf{69.89} & \underline{87.86} & \textbf{89.64} & \textbf{86.44} & \textbf{84.27} & \textbf{89.68}\\\bottomrule\end{tabular*}\end{center}

  \end{table*}%

We compare against memory and neighborhood models \citep{kumar2019jodie,wang2021tcl,luo2022nat,liu2026modaltgl}, sequence and mixing models \citep{cong2023graphmixer,yu2023dygformer,li2025dygmamba}, recent temporal predictors \citep{xu2026moment,peng2025tidformer,pan2025lightdyg,xu2026tcsd}, and EdgeBank as a memory-only reference \citep{poursafaei2022edgebank}. Appendix~\ref{app:results} reports full 14-graph tables, input adaptations, and missing baseline entries.

\subsection{Performance of Base Predictors and Full Model}
\paragraph{Overall performance.}
The two base predictors alone achieve 89.22\% mean inductive AP (Table~\ref{tab:main} and Figure~\ref{fig:panorama}), compared with 85.28\% for DyGFormer, the highest-scoring external baseline with full 14-graph coverage. Even a post-hoc oracle reference taking the highest external AP separately on each graph averages 86.89\%. LightTGL reaches 89.68\%, a mean gain of 2.79 percentage points computed before rounding, and attains the highest three-seed mean inductive AP and ROC-AUC on all 14 graphs.

\paragraph{Different sources of improvement.}
The gains arise from different mechanisms across graphs. On ML1M, where a repeat-pair memory produces nearly tied rankings, a viewer's prior films still inform unseen candidates and the base score already separates them strongly. On Stack-E, by contrast, the base score trails DyGFormer by 1.73 points, whereas adding learned matching and score correction moves it 0.40 points ahead. This contrast motivates testing precomputed summaries and learned attribute matching separately.

\paragraph{All test events.}
On the full transductive test period, LightTGL averages 93.40\% AP and 92.99\% ROC-AUC, leading on 13 of 14 graphs on both metrics and trailing only LightDyG on Stack-E (97.41\% vs.\ 97.16\% AP). Because the transductive and inductive sets overlap, their gap does not isolate the effect of unseen nodes alone.

\subsection{Runtime Breakdown and Stage-Level Cost}
\figwide{.90}{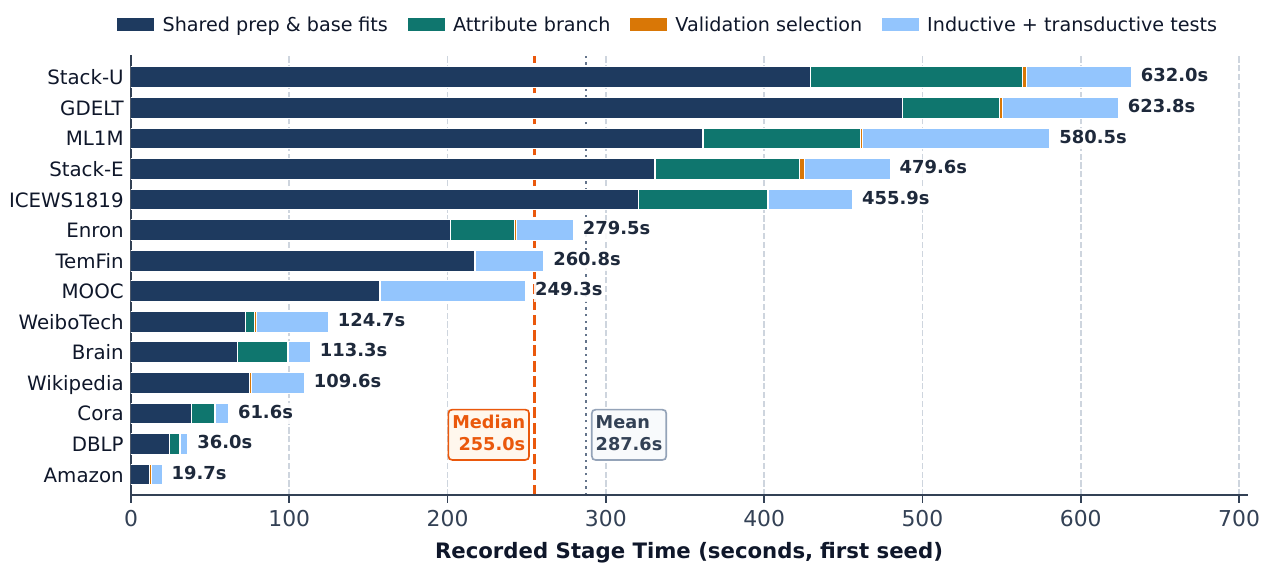}{Time by stage for the first seed. Each bar sums recorded stage durations. Shared work includes training and validation features, both base fits, and the source preference model; the attribute stage includes its encoder and scoring head.}{fig:runtime}
Our timing audit accounts for feature construction, model fitting, validation selection, and both test passes (including branches that validation ultimately excludes, such as the 31.61-second attribute branch on Brain). Because the two CPU base learners (detailed tree and compact CfC) and two GPU matching branches (source preference and neighbor attribute) are mutually independent once training features are built---and the inductive and transductive evaluations are likewise independent once test features are built---we evaluate efficiency using the theoretical parallel critical-path time $t_{\text{feat,fit}} + \max(t_{\text{tree}}, t_{\text{CfC}}, t_{\text{pref}}, t_{\text{attr}}) + t_{\text{val}} + t_{\text{feat,test}} + \max(t_{\text{ind}}, t_{\text{trans}})$. Across the 14 graphs, this parallel minimum averages 216.67 seconds (median 216.12 seconds), ranging from 17.37 seconds on Amazon to 473.99 seconds on GDELT.

For reference against a strong neural sequence baseline, archived first-seed DyGFormer runs (covering training, validation, and testing, without consistently including preprocessing) average 16,898.58 seconds (281.64 minutes) per graph across the same 14 graphs. Comparing LightTGL's complete theoretical parallel time against this partial archived DyGFormer time yields a $77.99\times$ aggregate reduction, with a median per-graph ratio of $53.00\times$ (ranging from $12.95\times$ on Amazon to $183.67\times$ on Brain; Appendix~\ref{app:cost}). Because the two sets of records come from different hardware environments and implementations, these ratios reflect practical end-to-end cost differences rather than a same-machine microbenchmark.

Figure~\ref{fig:runtime} further decomposes the recorded stage durations under a full-serial upper bound (summing every stage sequentially without parallelism): the median is 255.03 seconds and the mean is 287.59 seconds (19.68 seconds on Amazon to 631.98 seconds on Stack-U), where shared work accounts for 69.4\%, the attribute branch averages 40.41 seconds, and validation selection averages only 1.34 seconds. Omitting both GPU matching branches yields a pure-CPU Base configuration (0 GiB GPU memory, 89.22\% mean inductive AP) whose stage-sum serial time drops by 46.10 seconds on average to 241.48 seconds mean (239.35 seconds median, a $69.98\times$ aggregate reduction over archived DyGFormer runs), and whose two-learner CPU parallel critical path averages 215.76 seconds (216.12 seconds median, $78.32\times$ aggregate reduction). Appendix~\ref{app:cost} lists both the parallel comparison table and the full per-stage serial breakdown.

\section{Analysis of Feature Families, Dual Views, and Learned Matching}
\subsection{Standalone and Leave-One-Out Family Contributions}
\figwide{.94}{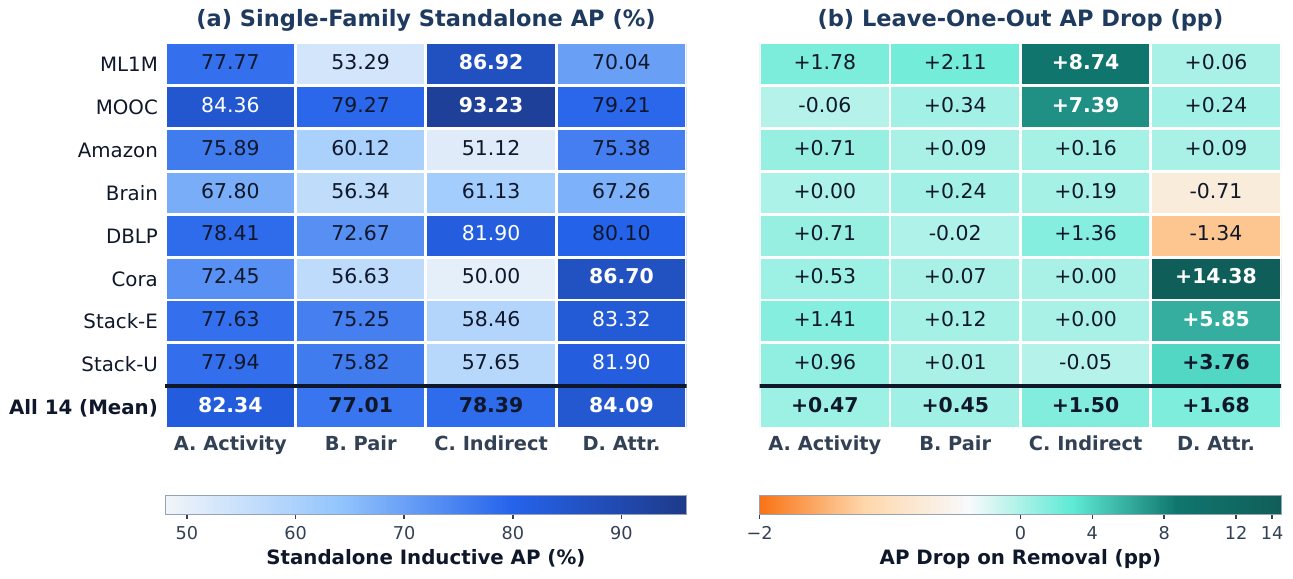}{Four families of comparisons under the same tree learner. Left: inductive AP using one family alone. Right: full-tree AP minus AP after removing that family and refitting (negative entries indicate removal helped). The bottom row averages all 14 graphs.}{fig:families}
Refitting a tree with each family alone versus removing that family from the full input yields complementary insights (Figure~\ref{fig:families}). Node activity achieves 82.34\% standalone inductive AP, ahead of 78.39\% for indirect links, yet removing activity costs only 0.47 points compared with 1.50 points for indirect links, indicating that other families preserve much of what activity supplies.

\paragraph{When the same pair has little history.}
On ML1M, positive and negative candidates share identical values across all 27 pair-history columns in about 88.7\% of queries; pair history alone scores 53.29\% AP, yet removing it still costs 2.11 points because it breaks ties on the remaining queries and separates scores across queries within each batch. Removing indirect links costs 8.74 points on ML1M and 7.39 points on MOOC, showing that earlier contacts with other targets provide crucial evidence when direct pair history is absent.

\paragraph{When attributes carry the prediction.}
Removing attribute matches costs 14.38 points on Cora but improves AP by 1.34 points on DBLP, giving a 14-graph mean drop of 1.68 points and a median of only 0.08. Thus, the same feature family can be indispensable on one graph and harmful on another; we next track individual candidate pairs to see whether this trade-off also occurs within a single graph.

\subsection{Preserving Correct Decisions with a Compact View}\label{sec:views}
\figwide{.94}{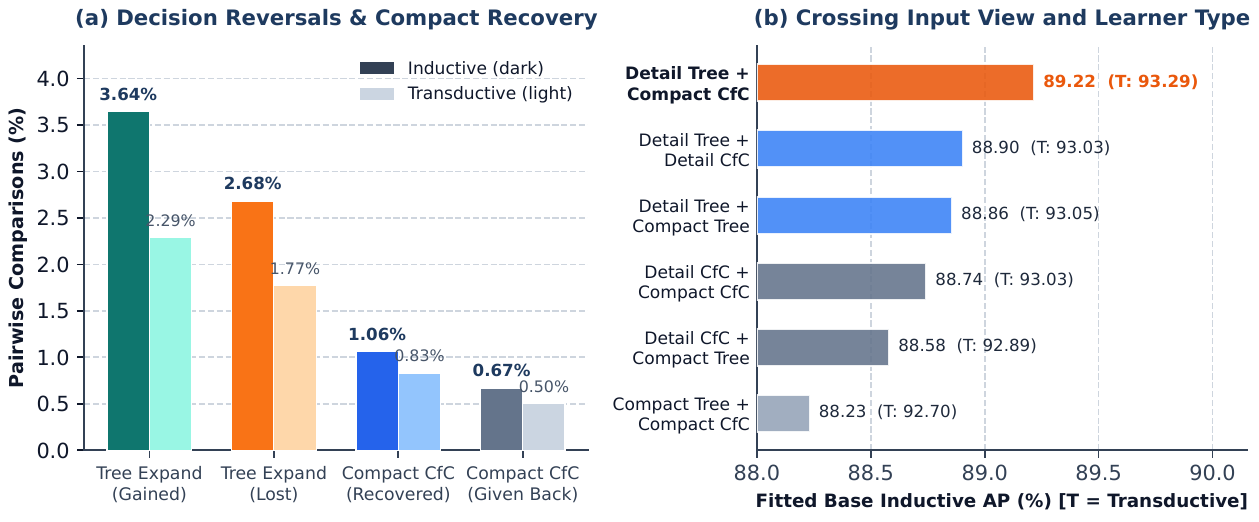}{Dual-view decision reversals and cross-design comparison across 14 graphs. (a) Share of pairwise comparisons gained and lost when expanding the tree from compact to detailed features, and how much of the lost set is recovered by the compact CfC. (b) Fitted base AP when crossing input view (detailed vs.\ compact) with learner type (tree vs.\ CfC).}{fig:views}
  \begin{table}[t]
    \caption{Mean AP across 14 graphs before matching and correction. Eq.\ assigns half the weight to each predictor; Fit.\ selects the weight by validation AP per graph and seed.}
    \label{tab:cross}
    \begin{center}\scriptsize
\setlength{\tabcolsep}{1.5pt}\begin{tabular*}{\linewidth}{@{\extracolsep{\fill}}lrrrr@{}}\toprule
Scorers & Ind.\ eq. & Ind.\ fit. & Tr.\ eq. & Tr.\ fit.\\\midrule
Detailed tree / detailed CfC & 88.885 & 88.904 & 93.050 & 93.032\\
Compact tree / compact CfC & 88.137 & 88.232 & 92.687 & 92.697\\
Detailed tree / compact tree & 88.606 & 88.857 & 92.959 & 93.045\\
Detailed CfC / compact CfC & 88.477 & 88.744 & 92.893 & 93.032\\
Detailed CfC / compact tree & 88.602 & 88.581 & 92.930 & 92.887\\
Detailed tree / compact CfC & 88.914 & 89.217 & 93.198 & 93.292\\\bottomrule\end{tabular*}\end{center}

  \end{table}%

\paragraph{Following the same examples.}
Holding the learner fixed, we compare every positive against every negative within each evaluation group (as in batch AUC), counting strict reversals while keeping ties separate and averaging across groups, graphs, and seeds (Figure~\ref{fig:views}(a)). Expanding a tree from the compact to the detailed view flips 3.644\% of comparisons from incorrect to correct, but flips 2.678\% in the reverse direction; for CfC the corresponding rates are 4.177\% and 3.872\%. We term this trade-off \emph{feature-expansion reversal}: both learners gain on balance while surrendering a nontrivial fraction of previously correct decisions.

\paragraph{Recovering lost comparisons.}
Pairing the detailed tree with the compact CfC recovers 1.063\% of all comparisons from the 2.678\% lost by the tree (about 40\% of that lost subset), while giving back 0.665\% from the 3.644\% that the tree gained. Because these two subsets exclude pairs on which the trees agreed, their difference accounts for only part of the net change, showing that useful decisions survive in the compact view without attributing each individual flip to a single added column.

\paragraph{Separating the input from the learner.}
Table~\ref{tab:cross} and Figure~\ref{fig:views}(b) vary one design axis at a time. Fixing the detailed tree, pairing it with a compact CfC rather than a compact tree adds 0.36 points of mean inductive AP; fixing both learner types, giving CfC the compact view rather than the detailed one adds 0.31 points. The two effects are nearly additive, suggesting that input granularity and inductive bias act as separable design choices rather than a single coupled hyperparameter. On Brain, validation assigns 75\% weight to the compact CfC across all three seeds, raising AP from 68.11\% (both detailed) to 69.89\%.

Validation weighting is essential to realize this gain: under equal weights the gap between input choices shrinks to 0.029 points, whereas with validation weighting the compact variant wins on six of 14 graphs, combining both predictors in 30 of 42 runs and selecting a single predictor in the remaining 12. Retaining two views therefore helps without forcing every graph to use the same mixture.

\subsection{Contribution of Learned Matching Branches}
\figwide{.94}{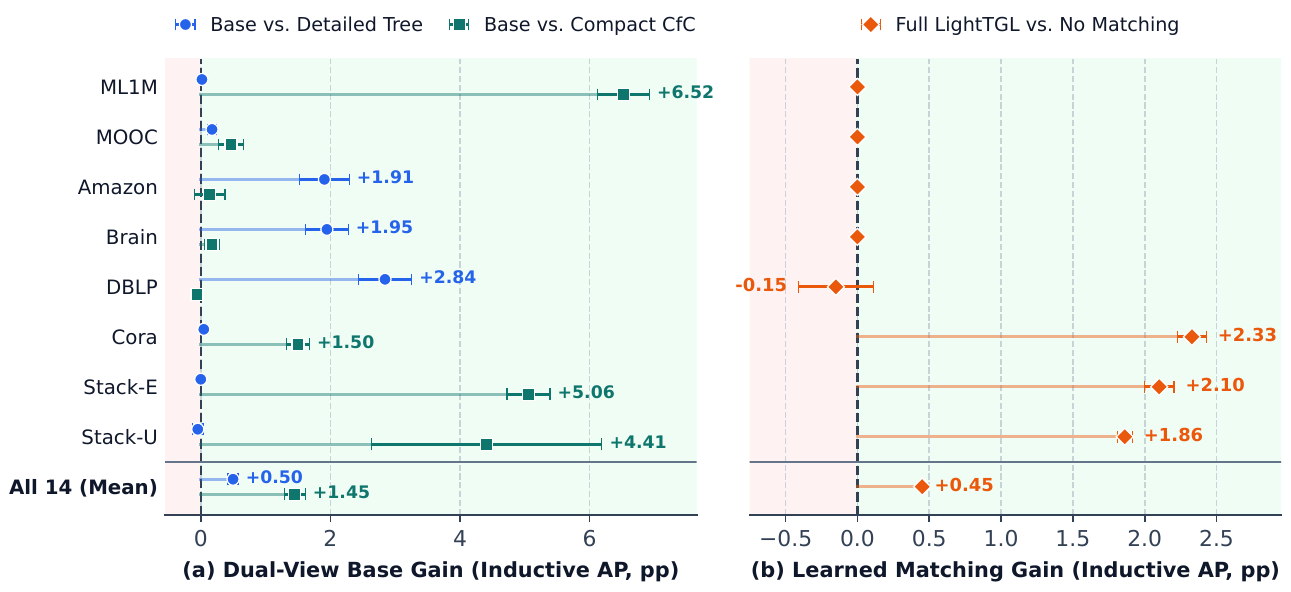}{Inductive AP differences across 14 graphs. Left: base combination minus each single predictor. Right: complete model minus a control with both matching branches removed and score correction refitted. Error bars show one sample standard deviation of paired differences over three seeds.}{fig:structure}
Keeping all explicit features intact while removing both learned matching branches and refitting the final correction reduces mean AP by 0.451 points inductively and 0.119 points transductively (Figure~\ref{fig:structure}).

Cora highlights the difference between precomputed attribute statistics and learned matching: attribute matches alone give the tree 86.70\% AP, yet even with both base predictors and explicit attributes present, removing learned matching costs another 2.33 points, alongside drops of 2.10 points on Stack-E and 1.86 points on Stack-U. Pooled summaries can signal overall compatibility without identifying which specific recent neighbor supplied it, although joint removal cannot isolate the gain to a single matching branch.

Conversely, validation selects neither matching branch in any seed on Amazon and Brain, and on DBLP the complete model trails the no-matching control by 0.15 points, showing that validation gains do not always transfer. More broadly, across all four graphs without node attributes (MOOC, Amazon, TemFin, and Wikipedia), learned matching adds 0.000 inductive AP (Appendix~\ref{app:components}), indicating that purely structural temporal evidence is already captured by the precomputed base predictors without online node embeddings or GPU matching. Across all 14 graphs, the final score correction shifts inductive AP only from 89.656\% to 89.676\% and transductive AP from 93.412\% to 93.404\%, confirming that nearly all improvement over the base predictors comes from learned matching rather than post-hoc calibration.

\section{Discussion and Conclusion}
A practical criterion for deciding what to precompute is to ask what changes when the learner updates its parameters. Activity counts, indirect paths, and fixed attribute summaries stay constant for a given training query, whereas their relative weights and fine-grained neighbor matches must be learned. Pairing a detailed tree with a compact view recovers a meaningful share of decisions lost during feature expansion, while the benefits of neural matching concentrate on a small subset of attribute-rich graphs: purely structural evidence is largely precomputable without online node embeddings, whereas fine-grained conditioning over high-dimensional attributes remains the primary regime where learned matching pays off.

Because the base predictors alone reach within 0.46 points of full inductive AP and 0.11 points of full transductive AP on average, they provide a strong, low-overhead starting point under tight compute budgets, though averages understate the cost of dropping learned matching on Cora, Stack-E, and Stack-U. Finally, in settings with dynamically changing negative samples or full-catalog retrieval, storing a dense precomputed row for every candidate pair may be impractical; our sampled-negative protocol evaluates neither full-catalog retrieval quality nor catalog maintenance cost. Looking ahead, the same precomputation principle points toward a three-layer architecture for broader temporal graph tasks: a shared chronological state engine, task-specific feature views (such as domain-invariant statistics for cross-graph transfer, signed relational views for edge classification, or node-level summaries for clustering), and lightweight task-specific plug-ins where parameter-dependent matching still pays off.

\paragraph{Use of generative AI.}
The authors used AI assistance for research discussion, implementation, analysis of experimental records, literature review, figure preparation, and manuscript drafting.

\bibliography{references}
\bibliographystyle{icml2027}

\clearpage
\appendix
\onecolumn

\section{Evaluation Details and Score Selection}\label{app:selection}
\paragraph{Visibility.}
The node mask changes with the seed, and incident training interactions are removed before fitting projections. During evaluation, earlier real events can be retrieved under the feedback rule, including past events of nodes masked during training. The masking protocol therefore measures generalization to nodes absent from the training fit rather than restricting evaluation to their very first interactions; feedback windows govern the history available to each score, while metric batches determine which scores are ranked together.

\paragraph{Constructing the two views.}
We initialize time scales and projections from the retained training data. For supervised attribute matching, we use up to eight consecutive segments aligned to feedback windows so that each segment reads the mapping accumulated from earlier segments, and the final training map is applied to validation and testing. We identify the compact columns by the quantities they measure because feature positions vary with modality layout; all 42 graph--seed mappings select 122 distinct columns of the detailed view, and an absent modality contributes no learned attribute adjustment.

\paragraph{Learning preference and attribute scores.}
The preference model projects partner and event summaries to 24 dimensions, mixes the two decayed summaries with a learned time gate, and feeds the mixed summary, candidate projection, elementwise product, and three history descriptors into a 15-unit hidden layer trained with positive and negative logistic losses for four passes. The attribute encoder and its readout are fitted separately, and caching neighbor indices preserves the ability to apply dropout independently across neighbor positions during training.

\paragraph{Validation choices.}
We select $\rho$ first, then $\alpha$ against $b$, and finally the four history weights against $b+\alpha\Delta_A$. To decide whether each branch is active, we compare $b+\alpha\Delta_A$ and $b+w_g(H-b)$ separately against $b$ and retain a branch only when its gain exceeds 0.10 validation AP points under the same threshold on every graph. When neither branch is active, the score before correction equals $b$.

\paragraph{Score correction.}
Let $r$ indicate a repeated pair and set $z=s+\gamma r$, where validation determines the signed weight $\gamma$. We represent $z$ by five signed contributions, defined as
\[
 \mathbf d=(T,\,b-T,\,\alpha\Delta_A,\,s-b-\alpha\Delta_A,\,z-s).
\]
A measure of cancellation is $1-|z|/\max(\|\mathbf d\|_1,10^{-8})$, clipped to $[0,1]$. We transform each entry with $\tanh(d_i/3)$ and include its product with the cancellation measure (setting the fifth transformed entry to $r$ when $\gamma=0$), together with four additional descriptors summarizing repeat history. We fit regularized linear adjustments to positive--negative score differences on validation blocks, average their outputs, clip the adjustment to $[-3,3]$, and choose a multiplier from $\{0,0.25,0.5,1,2\}$. The correction is retained only if the validation gain exceeds both its block standard error and $10^{-5}$ in AP units, and is then frozen for both test settings.

\paragraph{Baseline inputs.}
We use archived runs under the common candidate protocol. TIDFormer sees positive and negative candidate identifiers in a shared pool, MoMent receives the same placeholder dimension for both, and LightDyG uses first appearances and neighbor occurrences before the query cutoff. On Cora, TCSD skipped all training batches because its target-conditioned history requirement was unmet, so we omit that entry and its all-graph mean.

\clearpage
\begingroup\renewcommand{\arraystretch}{0.84}\setlength{\topsep}{2pt}\setlength{\parskip}{0pt}
\section{All Graphs and Both Metrics}\label{app:results}
\noindent\textbf{Inductive evaluation.} Mean $\pm$ sample standard deviation over three seeds, in percent. The two blocks for each metric share the same evaluation groups. Stack-E and Stack-U denote Stack\_elec and Stack\_ubuntu.
\begin{center}\footnotesize
\setlength{\tabcolsep}{2pt}\begin{tabular*}{\linewidth}{@{\extracolsep{\fill}}lrrrrrrr@{}}\toprule
AP & JODIE & TCL & EdgeBank & NAT & DyGFormer & GraphMixer & DyG-Mamba\\\midrule
ML1M & 70.81$\pm$0.43 & 73.11$\pm$1.20 & 50.00$\pm$0.00 & 74.16$\pm$6.62 & 71.04$\pm$2.62 & 65.97$\pm$0.28 & 62.03$\pm$8.30\\
MOOC & 77.98$\pm$2.58 & 83.02$\pm$1.61 & 67.88$\pm$1.97 & 84.80$\pm$2.64 & 87.70$\pm$1.79 & 82.64$\pm$1.29 & 89.13$\pm$1.96\\
Amazon & 70.79$\pm$2.06 & 68.33$\pm$1.69 & 50.00$\pm$0.00 & 68.00$\pm$2.91 & 68.57$\pm$1.91 & 68.66$\pm$2.56 & 73.36$\pm$2.28\\
Brain & 62.24$\pm$2.58 & 64.58$\pm$1.28 & 54.44$\pm$0.33 & 60.64$\pm$0.33 & 65.23$\pm$0.81 & 56.52$\pm$4.81 & 64.75$\pm$2.51\\
DBLP & 67.33$\pm$2.52 & 74.64$\pm$0.63 & 72.05$\pm$0.73 & 83.87$\pm$1.06 & 82.29$\pm$0.80 & 62.67$\pm$1.08 & 82.17$\pm$1.78\\
Cora & 67.56$\pm$0.64 & 88.32$\pm$0.17 & 50.00$\pm$0.00 & 80.57$\pm$3.06 & 86.56$\pm$0.18 & 83.04$\pm$0.32 & 83.49$\pm$0.64\\
Stack-E & 70.62$\pm$0.26 & 84.65$\pm$0.30 & 54.91$\pm$0.16 & 67.87$\pm$13.83 & 86.04$\pm$0.56 & 74.90$\pm$0.34 & 74.92$\pm$1.97\\
Stack-U & 68.80$\pm$0.60 & 82.77$\pm$0.43 & 55.83$\pm$0.27 & 70.78$\pm$5.41 & 82.63$\pm$0.43 & 73.90$\pm$0.59 & 74.19$\pm$0.50\\
WeiboTech & 80.52$\pm$2.07 & 86.17$\pm$0.89 & 78.95$\pm$0.89 & 89.12$\pm$0.22 & 90.38$\pm$0.30 & 80.50$\pm$0.80 & 90.08$\pm$0.66\\
Enron & 93.49$\pm$0.42 & 92.45$\pm$1.80 & 85.25$\pm$1.68 & 93.70$\pm$0.65 & 94.81$\pm$0.94 & 87.43$\pm$0.58 & 94.31$\pm$0.41\\
GDELT & 89.89$\pm$1.84 & 91.49$\pm$1.76 & 75.36$\pm$1.55 & 92.74$\pm$0.94 & 92.95$\pm$1.35 & 88.28$\pm$2.89 & 92.39$\pm$0.68\\
TemFin & 78.16$\pm$0.34 & 85.63$\pm$0.14 & 79.44$\pm$0.14 & 88.88$\pm$0.18 & 89.01$\pm$0.14 & 78.42$\pm$0.09 & 88.94$\pm$0.09\\
Wikipedia & 93.91$\pm$0.15 & 97.33$\pm$0.35 & 93.21$\pm$0.17 & 97.94$\pm$0.10 & 98.71$\pm$0.06 & 95.91$\pm$0.61 & 98.86$\pm$0.13\\
ICEWS1819 & 95.76$\pm$0.21 & 98.17$\pm$0.04 & 85.73$\pm$0.31 & 97.09$\pm$0.26 & 98.05$\pm$0.12 & 96.48$\pm$0.08 & 98.04$\pm$0.09\\\bottomrule\end{tabular*}\end{center}
\begin{center}\footnotesize
\setlength{\tabcolsep}{2pt}\begin{tabular*}{\linewidth}{@{\extracolsep{\fill}}lrrrrrrr@{}}\toprule
AP & LightDyG & TIDFormer & ModalTGL & MoMent & TCSD & Base & LightTGL\\\midrule
ML1M & 75.22$\pm$1.04 & 77.77$\pm$0.89 & 80.79$\pm$0.90 & 65.80$\pm$0.76 & 71.08$\pm$0.33 & 91.57$\pm$0.11 & 91.57$\pm$0.11\\
MOOC & 84.08$\pm$2.18 & 90.21$\pm$0.44 & 86.38$\pm$2.77 & 84.12$\pm$2.24 & 83.64$\pm$2.06 & 95.46$\pm$0.07 & 95.51$\pm$0.22\\
Amazon & 71.04$\pm$2.50 & 67.92$\pm$2.34 & 69.97$\pm$2.99 & 68.35$\pm$1.65 & 64.23$\pm$1.31 & 77.90$\pm$2.32 & 77.90$\pm$2.32\\
Brain & 59.24$\pm$0.49 & 61.45$\pm$1.62 & 59.62$\pm$0.26 & 51.22$\pm$0.35 & 55.18$\pm$0.91 & 69.89$\pm$0.58 & 69.89$\pm$0.58\\
DBLP & 81.52$\pm$1.28 & 82.01$\pm$1.85 & 82.44$\pm$0.94 & 61.04$\pm$0.91 & 81.26$\pm$1.70 & 88.01$\pm$0.65 & 87.86$\pm$0.39\\
Cora & 68.80$\pm$0.57 & 64.81$\pm$12.85 & 69.10$\pm$0.78 & 75.00$\pm$0.92 & --- & 87.31$\pm$0.34 & 89.64$\pm$0.27\\
Stack-E & 85.39$\pm$0.73 & 77.80$\pm$0.28 & 65.66$\pm$0.44 & 79.23$\pm$0.14 & 77.27$\pm$0.60 & 84.31$\pm$0.09 & 86.44$\pm$0.16\\
Stack-U & 80.09$\pm$0.68 & 68.04$\pm$15.67 & 67.85$\pm$0.49 & 75.25$\pm$0.34 & 77.28$\pm$0.25 & 82.37$\pm$0.24 & 84.27$\pm$0.20\\
WeiboTech & 91.73$\pm$0.71 & 89.51$\pm$0.70 & 88.35$\pm$1.03 & 86.48$\pm$1.11 & 84.91$\pm$0.67 & 94.64$\pm$0.26 & 94.65$\pm$0.25\\
Enron & 93.85$\pm$0.52 & 93.42$\pm$0.73 & 93.10$\pm$0.65 & 90.81$\pm$0.36 & 86.48$\pm$0.83 & 96.20$\pm$0.70 & 96.35$\pm$0.52\\
GDELT & 92.20$\pm$1.33 & 91.36$\pm$1.03 & 92.05$\pm$0.72 & 93.24$\pm$0.82 & 89.51$\pm$2.44 & 94.56$\pm$0.83 & 94.56$\pm$0.84\\
TemFin & 88.94$\pm$0.08 & 75.73$\pm$22.28 & 87.40$\pm$0.38 & 78.97$\pm$0.11 & 86.34$\pm$0.21 & 89.20$\pm$0.10 & 89.20$\pm$0.10\\
Wikipedia & 98.79$\pm$0.06 & 98.70$\pm$0.13 & 97.77$\pm$0.10 & 96.19$\pm$0.53 & 98.24$\pm$0.12 & 99.27$\pm$0.03 & 99.27$\pm$0.03\\
ICEWS1819 & 96.43$\pm$0.16 & 96.78$\pm$0.30 & 96.46$\pm$0.14 & 97.61$\pm$0.13 & 95.59$\pm$0.24 & 98.36$\pm$0.06 & 98.36$\pm$0.06\\\bottomrule\end{tabular*}\end{center}
\begin{center}\footnotesize
\setlength{\tabcolsep}{2pt}\begin{tabular*}{\linewidth}{@{\extracolsep{\fill}}lrrrrrrr@{}}\toprule
AUC & JODIE & TCL & EdgeBank & NAT & DyGFormer & GraphMixer & DyG-Mamba\\\midrule
ML1M & 71.95$\pm$1.01 & 72.27$\pm$1.45 & 46.08$\pm$0.14 & 75.43$\pm$7.44 & 73.38$\pm$2.75 & 65.87$\pm$0.56 & 62.30$\pm$8.91\\
MOOC & 80.08$\pm$3.39 & 83.05$\pm$1.42 & 71.36$\pm$1.95 & 84.51$\pm$3.97 & 87.73$\pm$1.92 & 83.43$\pm$1.22 & 89.02$\pm$1.91\\
Amazon & 68.64$\pm$1.97 & 66.04$\pm$1.83 & 49.99$\pm$0.02 & 65.66$\pm$2.27 & 66.35$\pm$2.03 & 66.06$\pm$2.07 & 70.60$\pm$2.04\\
Brain & 60.57$\pm$2.38 & 63.93$\pm$0.94 & 55.22$\pm$0.33 & 56.43$\pm$0.59 & 63.84$\pm$0.99 & 55.42$\pm$6.03 & 63.09$\pm$3.30\\
DBLP & 67.07$\pm$1.98 & 72.91$\pm$0.44 & 72.35$\pm$0.73 & 79.37$\pm$0.97 & 76.34$\pm$1.01 & 61.35$\pm$1.53 & 75.71$\pm$2.06\\
Cora & 64.11$\pm$0.77 & 88.16$\pm$0.19 & 50.00$\pm$0.00 & 79.06$\pm$3.65 & 86.25$\pm$0.25 & 82.98$\pm$0.63 & 83.25$\pm$0.69\\
Stack-E & 71.75$\pm$0.30 & 84.63$\pm$0.20 & 54.97$\pm$0.15 & 66.61$\pm$14.10 & 84.56$\pm$0.60 & 74.62$\pm$0.33 & 71.47$\pm$1.80\\
Stack-U & 69.62$\pm$0.71 & 81.74$\pm$0.39 & 55.90$\pm$0.25 & 68.22$\pm$5.39 & 81.36$\pm$0.16 & 73.52$\pm$0.52 & 70.67$\pm$0.48\\
WeiboTech & 80.42$\pm$1.68 & 86.16$\pm$0.66 & 80.59$\pm$0.91 & 88.04$\pm$0.27 & 89.32$\pm$0.50 & 80.89$\pm$0.52 & 88.27$\pm$0.66\\
Enron & 93.30$\pm$0.22 & 92.14$\pm$1.81 & 85.78$\pm$1.64 & 92.61$\pm$1.11 & 94.50$\pm$1.01 & 87.36$\pm$0.48 & 93.40$\pm$0.65\\
GDELT & 90.29$\pm$1.54 & 91.38$\pm$1.49 & 81.72$\pm$0.85 & 92.18$\pm$0.88 & 92.70$\pm$1.20 & 88.06$\pm$2.57 & 91.58$\pm$0.61\\
TemFin & 70.38$\pm$0.37 & 79.77$\pm$0.20 & 79.47$\pm$0.14 & 83.84$\pm$0.23 & 84.07$\pm$0.16 & 72.00$\pm$0.08 & 83.88$\pm$0.14\\
Wikipedia & 93.16$\pm$0.27 & 96.71$\pm$0.50 & 93.81$\pm$0.19 & 97.57$\pm$0.15 & 98.52$\pm$0.09 & 95.30$\pm$0.75 & 98.72$\pm$0.15\\
ICEWS1819 & 95.20$\pm$0.19 & 98.06$\pm$0.04 & 87.38$\pm$0.17 & 96.49$\pm$0.30 & 97.86$\pm$0.12 & 96.32$\pm$0.09 & 97.76$\pm$0.09\\\bottomrule\end{tabular*}\end{center}
\begin{center}\footnotesize
\setlength{\tabcolsep}{2pt}\begin{tabular*}{\linewidth}{@{\extracolsep{\fill}}lrrrrrrr@{}}\toprule
AUC & LightDyG & TIDFormer & ModalTGL & MoMent & TCSD & Base & LightTGL\\\midrule
ML1M & 76.70$\pm$1.07 & 78.07$\pm$1.22 & 81.73$\pm$0.67 & 66.05$\pm$0.78 & 72.00$\pm$0.46 & 91.75$\pm$0.17 & 91.75$\pm$0.17\\
MOOC & 82.95$\pm$2.42 & 91.20$\pm$0.41 & 85.73$\pm$3.40 & 83.99$\pm$2.15 & 82.30$\pm$2.29 & 96.29$\pm$0.07 & 96.32$\pm$0.17\\
Amazon & 66.90$\pm$2.18 & 65.93$\pm$2.38 & 66.81$\pm$2.20 & 66.18$\pm$2.07 & 62.76$\pm$1.53 & 73.48$\pm$1.66 & 73.48$\pm$1.66\\
Brain & 54.32$\pm$0.78 & 58.13$\pm$3.03 & 55.95$\pm$0.78 & 48.22$\pm$0.56 & 52.79$\pm$0.91 & 68.54$\pm$0.74 & 68.54$\pm$0.74\\
DBLP & 75.26$\pm$1.02 & 76.18$\pm$2.22 & 77.59$\pm$0.83 & 60.12$\pm$1.51 & 76.28$\pm$1.39 & 85.39$\pm$0.74 & 85.20$\pm$0.43\\
Cora & 66.94$\pm$0.64 & 60.96$\pm$9.57 & 66.24$\pm$0.38 & 70.26$\pm$1.08 & --- & 86.40$\pm$0.38 & 89.31$\pm$0.29\\
Stack-E & 82.19$\pm$0.93 & 78.75$\pm$0.30 & 64.04$\pm$0.30 & 78.55$\pm$0.12 & 76.86$\pm$0.45 & 83.83$\pm$0.11 & 86.09$\pm$0.11\\
Stack-U & 77.06$\pm$0.77 & 68.39$\pm$15.95 & 65.58$\pm$0.27 & 73.39$\pm$0.41 & 75.97$\pm$0.29 & 80.87$\pm$0.28 & 83.10$\pm$0.27\\
WeiboTech & 90.92$\pm$0.93 & 88.53$\pm$0.77 & 86.44$\pm$1.28 & 83.09$\pm$1.46 & 81.78$\pm$0.77 & 93.82$\pm$0.32 & 93.85$\pm$0.28\\
Enron & 93.27$\pm$0.73 & 92.90$\pm$0.75 & 91.99$\pm$0.66 & 89.85$\pm$0.59 & 84.56$\pm$0.54 & 95.61$\pm$1.10 & 95.99$\pm$0.64\\
GDELT & 91.62$\pm$1.28 & 90.95$\pm$1.16 & 91.78$\pm$0.86 & 92.53$\pm$0.81 & 89.08$\pm$2.18 & 94.03$\pm$0.82 & 94.03$\pm$0.83\\
TemFin & 83.97$\pm$0.16 & 72.39$\pm$19.39 & 82.24$\pm$0.47 & 72.80$\pm$0.05 & 80.77$\pm$0.32 & 84.34$\pm$0.18 & 84.34$\pm$0.18\\
Wikipedia & 98.63$\pm$0.05 & 98.62$\pm$0.10 & 97.49$\pm$0.17 & 95.58$\pm$0.66 & 97.80$\pm$0.13 & 99.21$\pm$0.04 & 99.21$\pm$0.04\\
ICEWS1819 & 95.73$\pm$0.18 & 96.30$\pm$0.45 & 95.96$\pm$0.09 & 97.36$\pm$0.14 & 94.76$\pm$0.36 & 98.12$\pm$0.06 & 98.12$\pm$0.06\\\bottomrule\end{tabular*}\end{center}

\clearpage
\subsection*{Transductive Evaluation}
Mean $\pm$ sample standard deviation over three seeds, in percent. These scores cover the full test period. Base and LightTGL share the same fitted base predictors.
\begin{center}\footnotesize
\setlength{\tabcolsep}{2pt}\begin{tabular*}{\linewidth}{@{\extracolsep{\fill}}lrrrrrrr@{}}\toprule
AP & JODIE & TCL & EdgeBank & NAT & DyGFormer & GraphMixer & DyG-Mamba\\\midrule
ML1M & 71.37$\pm$1.50 & 81.37$\pm$1.81 & 50.00$\pm$0.00 & 74.98$\pm$7.27 & 73.24$\pm$2.12 & 68.36$\pm$0.75 & 66.88$\pm$13.39\\
MOOC & 81.72$\pm$1.58 & 82.78$\pm$1.37 & 64.83$\pm$0.00 & 86.88$\pm$2.02 & 87.69$\pm$0.67 & 82.51$\pm$0.42 & 89.59$\pm$0.87\\
Amazon & 78.05$\pm$0.40 & 71.89$\pm$0.37 & 50.00$\pm$0.00 & 71.47$\pm$0.98 & 72.48$\pm$0.09 & 72.30$\pm$0.10 & 77.41$\pm$0.47\\
Brain & 64.74$\pm$8.59 & 65.95$\pm$0.27 & 55.39$\pm$0.00 & 62.69$\pm$0.31 & 67.05$\pm$0.17 & 59.15$\pm$4.07 & 65.96$\pm$2.77\\
DBLP & 83.21$\pm$0.59 & 77.47$\pm$1.04 & 73.52$\pm$0.00 & 86.87$\pm$0.23 & 85.59$\pm$0.09 & 67.44$\pm$0.03 & 84.68$\pm$0.45\\
Cora & 85.06$\pm$0.05 & 93.26$\pm$0.18 & 50.00$\pm$0.00 & 89.94$\pm$1.72 & 92.16$\pm$0.32 & 88.24$\pm$0.36 & 92.49$\pm$0.17\\
Stack-E & 93.18$\pm$0.20 & 96.81$\pm$0.06 & 54.84$\pm$0.00 & 85.03$\pm$11.80 & 96.09$\pm$3.15 & 94.35$\pm$0.01 & 96.05$\pm$0.60\\
Stack-U & 91.93$\pm$0.50 & 95.80$\pm$0.10 & 55.90$\pm$0.00 & 88.76$\pm$1.44 & 95.81$\pm$0.12 & 93.49$\pm$0.06 & 94.72$\pm$0.05\\
WeiboTech & 91.28$\pm$1.73 & 94.94$\pm$0.41 & 81.31$\pm$0.00 & 96.78$\pm$0.03 & 95.47$\pm$0.19 & 92.51$\pm$0.29 & 97.05$\pm$0.09\\
Enron & 97.55$\pm$0.25 & 97.34$\pm$0.43 & 86.11$\pm$0.00 & 97.98$\pm$0.13 & 97.40$\pm$0.46 & 94.85$\pm$0.28 & 98.10$\pm$0.16\\
GDELT & 95.31$\pm$0.17 & 96.81$\pm$0.05 & 83.69$\pm$0.00 & 96.02$\pm$0.17 & 97.03$\pm$0.02 & 95.63$\pm$0.09 & 95.87$\pm$0.23\\
TemFin & 88.59$\pm$0.19 & 91.21$\pm$0.03 & 84.40$\pm$0.00 & 93.43$\pm$0.07 & 93.38$\pm$0.01 & 87.09$\pm$0.02 & 93.44$\pm$0.03\\
Wikipedia & 96.19$\pm$0.17 & 97.79$\pm$0.04 & 93.77$\pm$0.00 & 98.60$\pm$0.06 & 98.96$\pm$0.01 & 97.14$\pm$0.12 & 99.12$\pm$0.03\\
ICEWS1819 & 98.28$\pm$0.06 & 99.24$\pm$0.08 & 87.87$\pm$0.00 & 98.82$\pm$0.13 & 99.21$\pm$0.01 & 98.69$\pm$0.02 & 99.22$\pm$0.01\\\bottomrule\end{tabular*}\end{center}
\begin{center}\footnotesize
\setlength{\tabcolsep}{2pt}\begin{tabular*}{\linewidth}{@{\extracolsep{\fill}}lrrrrrrr@{}}\toprule
AP & LightDyG & TIDFormer & ModalTGL & MoMent & TCSD & Base & LightTGL\\\midrule
ML1M & 76.82$\pm$0.83 & 80.39$\pm$0.62 & 79.60$\pm$1.56 & 73.96$\pm$0.07 & 84.92$\pm$0.16 & 91.93$\pm$0.03 & 91.93$\pm$0.03\\
MOOC & 83.48$\pm$0.52 & 90.40$\pm$0.39 & 85.47$\pm$3.77 & 81.51$\pm$0.53 & 90.56$\pm$1.58 & 95.40$\pm$0.08 & 95.31$\pm$0.20\\
Amazon & 73.76$\pm$0.11 & 72.50$\pm$0.35 & 73.91$\pm$1.78 & 72.21$\pm$0.23 & 71.47$\pm$1.82 & 83.93$\pm$0.23 & 83.93$\pm$0.23\\
Brain & 61.19$\pm$0.14 & 62.66$\pm$0.87 & 61.32$\pm$0.81 & 54.58$\pm$0.04 & 61.58$\pm$0.35 & 71.29$\pm$0.15 & 71.29$\pm$0.15\\
DBLP & 85.36$\pm$0.42 & 85.81$\pm$0.28 & 86.51$\pm$0.12 & 63.80$\pm$0.38 & 84.66$\pm$0.15 & 90.18$\pm$0.23 & 90.05$\pm$0.34\\
Cora & 79.21$\pm$1.05 & 73.32$\pm$20.20 & 82.50$\pm$0.13 & 85.29$\pm$0.11 & --- & 93.65$\pm$0.08 & 94.65$\pm$0.10\\
Stack-E & 97.41$\pm$0.09 & 94.95$\pm$0.24 & 86.31$\pm$0.46 & 96.45$\pm$0.02 & 94.85$\pm$0.18 & 96.72$\pm$0.03 & 97.16$\pm$0.01\\
Stack-U & 94.41$\pm$0.15 & 79.48$\pm$25.53 & 88.25$\pm$0.59 & 95.24$\pm$0.08 & 94.23$\pm$0.05 & 95.74$\pm$0.01 & 96.13$\pm$0.07\\
WeiboTech & 96.88$\pm$0.25 & 96.52$\pm$0.23 & 96.06$\pm$1.33 & 95.78$\pm$0.10 & 93.52$\pm$0.51 & 98.38$\pm$0.05 & 98.38$\pm$0.05\\
Enron & 97.67$\pm$0.12 & 97.44$\pm$0.11 & 97.08$\pm$0.57 & 96.81$\pm$0.08 & 95.08$\pm$0.04 & 98.67$\pm$0.02 & 98.64$\pm$0.08\\
GDELT & 96.26$\pm$0.04 & 95.88$\pm$0.22 & 96.19$\pm$0.12 & 96.23$\pm$0.14 & 96.08$\pm$0.01 & 97.45$\pm$0.02 & 97.45$\pm$0.02\\
TemFin & 93.37$\pm$0.04 & 78.84$\pm$24.98 & 92.49$\pm$0.30 & 86.98$\pm$0.02 & 92.08$\pm$0.02 & 93.94$\pm$0.01 & 93.94$\pm$0.01\\
Wikipedia & 98.99$\pm$0.01 & 99.13$\pm$0.03 & 98.52$\pm$0.04 & 96.67$\pm$0.03 & 98.88$\pm$0.03 & 99.47$\pm$0.02 & 99.46$\pm$0.02\\
ICEWS1819 & 98.53$\pm$0.01 & 98.74$\pm$0.19 & 98.62$\pm$0.03 & 99.03$\pm$0.03 & 98.44$\pm$0.04 & 99.35$\pm$0.00 & 99.35$\pm$0.00\\\bottomrule\end{tabular*}\end{center}
\begin{center}\footnotesize
\setlength{\tabcolsep}{2pt}\begin{tabular*}{\linewidth}{@{\extracolsep{\fill}}lrrrrrrr@{}}\toprule
AUC & JODIE & TCL & EdgeBank & NAT & DyGFormer & GraphMixer & DyG-Mamba\\\midrule
ML1M & 73.72$\pm$1.58 & 80.69$\pm$1.94 & 45.80$\pm$0.00 & 76.82$\pm$8.12 & 76.14$\pm$2.27 & 69.17$\pm$0.92 & 68.10$\pm$12.67\\
MOOC & 84.14$\pm$1.28 & 82.84$\pm$1.08 & 68.62$\pm$0.00 & 87.63$\pm$2.10 & 87.80$\pm$0.68 & 83.16$\pm$0.54 & 90.11$\pm$0.85\\
Amazon & 78.84$\pm$0.41 & 67.81$\pm$0.09 & 49.98$\pm$0.00 & 67.23$\pm$0.41 & 68.05$\pm$0.08 & 67.89$\pm$0.34 & 75.33$\pm$0.21\\
Brain & 64.84$\pm$8.66 & 64.84$\pm$0.31 & 56.36$\pm$0.00 & 58.02$\pm$0.53 & 65.22$\pm$0.18 & 58.09$\pm$4.91 & 63.47$\pm$4.11\\
DBLP & 83.72$\pm$0.68 & 76.31$\pm$0.92 & 73.67$\pm$0.00 & 84.06$\pm$0.30 & 81.60$\pm$0.14 & 66.80$\pm$0.53 & 79.73$\pm$0.88\\
Cora & 85.19$\pm$0.03 & 93.15$\pm$0.12 & 50.00$\pm$0.00 & 89.54$\pm$1.98 & 91.89$\pm$0.49 & 88.06$\pm$0.37 & 92.46$\pm$0.17\\
Stack-E & 94.77$\pm$0.18 & 97.26$\pm$0.03 & 54.94$\pm$0.00 & 88.45$\pm$7.41 & 97.31$\pm$1.63 & 95.57$\pm$0.07 & 96.75$\pm$0.60\\
Stack-U & 93.64$\pm$0.39 & 96.25$\pm$0.09 & 55.97$\pm$0.00 & 89.37$\pm$1.67 & 96.30$\pm$0.13 & 94.76$\pm$0.01 & 95.59$\pm$0.10\\
WeiboTech & 91.23$\pm$1.97 & 94.90$\pm$0.32 & 81.97$\pm$0.00 & 96.70$\pm$0.04 & 94.60$\pm$0.14 & 92.83$\pm$0.31 & 96.73$\pm$0.10\\
Enron & 97.73$\pm$0.19 & 97.39$\pm$0.34 & 86.28$\pm$0.00 & 97.88$\pm$0.21 & 97.20$\pm$0.56 & 95.05$\pm$0.32 & 98.00$\pm$0.19\\
GDELT & 95.89$\pm$0.10 & 96.88$\pm$0.04 & 87.65$\pm$0.00 & 96.22$\pm$0.17 & 97.06$\pm$0.02 & 95.75$\pm$0.08 & 96.00$\pm$0.22\\
TemFin & 84.88$\pm$0.21 & 87.80$\pm$0.04 & 84.41$\pm$0.00 & 90.71$\pm$0.10 & 90.61$\pm$0.02 & 83.06$\pm$0.04 & 90.73$\pm$0.04\\
Wikipedia & 95.93$\pm$0.11 & 97.27$\pm$0.08 & 94.17$\pm$0.00 & 98.36$\pm$0.09 & 98.83$\pm$0.01 & 96.74$\pm$0.14 & 99.02$\pm$0.05\\
ICEWS1819 & 98.19$\pm$0.07 & 99.19$\pm$0.08 & 88.44$\pm$0.00 & 98.68$\pm$0.14 & 99.12$\pm$0.02 & 98.62$\pm$0.02 & 99.15$\pm$0.01\\\bottomrule\end{tabular*}\end{center}
\begin{center}\footnotesize
\setlength{\tabcolsep}{2pt}\begin{tabular*}{\linewidth}{@{\extracolsep{\fill}}lrrrrrrr@{}}\toprule
AUC & LightDyG & TIDFormer & ModalTGL & MoMent & TCSD & Base & LightTGL\\\midrule
ML1M & 78.63$\pm$0.83 & 81.14$\pm$0.82 & 81.60$\pm$1.07 & 75.19$\pm$0.09 & 84.39$\pm$0.14 & 92.34$\pm$0.03 & 92.34$\pm$0.03\\
MOOC & 82.27$\pm$0.62 & 91.41$\pm$0.41 & 85.39$\pm$4.68 & 82.33$\pm$0.53 & 89.66$\pm$2.04 & 96.22$\pm$0.05 & 96.16$\pm$0.11\\
Amazon & 68.80$\pm$0.19 & 67.99$\pm$0.41 & 69.03$\pm$1.30 & 67.85$\pm$0.09 & 66.84$\pm$2.63 & 82.62$\pm$0.23 & 82.62$\pm$0.23\\
Brain & 56.29$\pm$0.26 & 58.65$\pm$1.60 & 56.86$\pm$1.43 & 52.54$\pm$0.04 & 57.57$\pm$0.38 & 69.47$\pm$0.20 & 69.47$\pm$0.20\\
DBLP & 81.38$\pm$0.84 & 82.10$\pm$0.27 & 83.71$\pm$0.36 & 62.49$\pm$0.36 & 80.12$\pm$0.24 & 88.35$\pm$0.28 & 88.13$\pm$0.41\\
Cora & 77.30$\pm$1.53 & 72.05$\pm$19.12 & 81.16$\pm$0.38 & 83.46$\pm$0.17 & --- & 93.50$\pm$0.06 & 94.62$\pm$0.10\\
Stack-E & 97.98$\pm$0.11 & 96.09$\pm$0.27 & 89.64$\pm$0.47 & 97.00$\pm$0.02 & 95.93$\pm$0.08 & 97.23$\pm$0.02 & 97.55$\pm$0.01\\
Stack-U & 95.38$\pm$0.15 & 80.27$\pm$26.21 & 89.06$\pm$0.45 & 95.81$\pm$0.10 & 95.08$\pm$0.03 & 96.25$\pm$0.01 & 96.52$\pm$0.05\\
WeiboTech & 96.46$\pm$0.25 & 96.41$\pm$0.25 & 95.67$\pm$1.57 & 95.28$\pm$0.11 & 92.42$\pm$0.70 & 98.23$\pm$0.04 & 98.23$\pm$0.04\\
Enron & 97.54$\pm$0.14 & 97.36$\pm$0.15 & 96.83$\pm$0.73 & 96.91$\pm$0.09 & 94.86$\pm$0.18 & 98.56$\pm$0.04 & 98.58$\pm$0.07\\
GDELT & 96.31$\pm$0.03 & 96.02$\pm$0.14 & 96.33$\pm$0.09 & 96.30$\pm$0.12 & 95.96$\pm$0.02 & 97.40$\pm$0.02 & 97.40$\pm$0.02\\
TemFin & 90.59$\pm$0.07 & 77.03$\pm$23.41 & 89.62$\pm$0.36 & 82.89$\pm$0.04 & 88.87$\pm$0.03 & 91.52$\pm$0.01 & 91.52$\pm$0.01\\
Wikipedia & 98.88$\pm$0.01 & 99.08$\pm$0.05 & 98.33$\pm$0.05 & 96.32$\pm$0.03 & 98.66$\pm$0.03 & 99.44$\pm$0.02 & 99.44$\pm$0.02\\
ICEWS1819 & 98.27$\pm$0.01 & 98.58$\pm$0.26 & 98.51$\pm$0.04 & 98.96$\pm$0.03 & 98.17$\pm$0.06 & 99.28$\pm$0.00 & 99.27$\pm$0.00\\\bottomrule\end{tabular*}\end{center}

\clearpage
\endgroup
\renewcommand{\arraystretch}{0.84}

\section{Feature Families and Model Components}\label{app:components}
\figone{1}{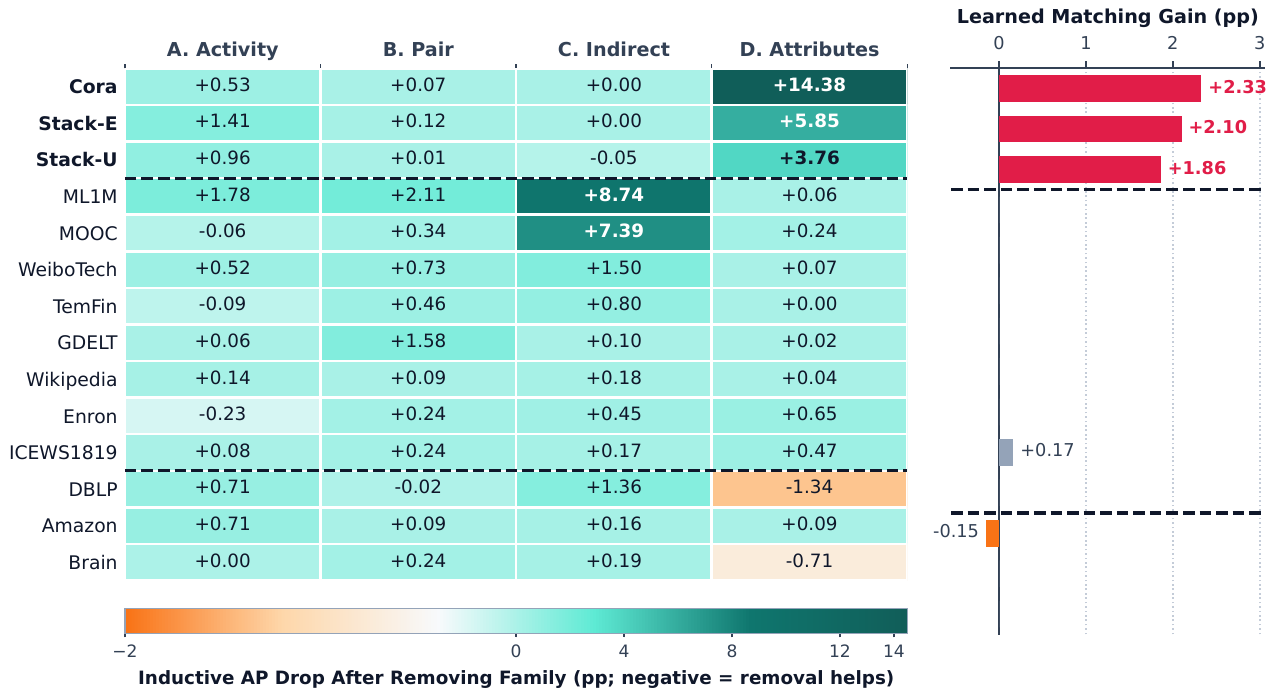}{Complete 14-graph feature-removal atlas paired with learned matching gains. Left: inductive AP drop after removing each feature family (grouped into attribute-dominated, indirect-link-dominated, and activity/pair-dominated regimes). Right: corresponding inductive AP gain from learned matching (LightTGL minus no-matching control), showing that the three graphs with the largest attribute drop (Cora, Stack-E, Stack-U) are precisely the three graphs where learned matching yields its largest gains.}{fig:atlas}
For each graph we refit a tree with all features, with one family alone, and with one family removed (Figure~\ref{fig:atlas}). A denotes activity, B pair history, C indirect links, and D attribute matches. Only columns report AP in percent, and Drop columns report full AP minus reduced AP in percentage points (rounded after subtraction).
\subsection*{Inductive Feature Comparisons}
\begin{center}\small
\setlength{\tabcolsep}{2pt}\begin{tabular*}{\linewidth}{@{\extracolsep{\fill}}lrrrrrrrrr@{}}\toprule
Graph & All & Only A & Only B & Only C & Only D & Drop A & Drop B & Drop C & Drop D\\\midrule
ML1M & 91.55 & 77.77 & 53.29 & 86.92 & 70.04 & 1.78 & 2.11 & 8.74 & 0.06\\
MOOC & 95.28 & 84.36 & 79.27 & 93.23 & 79.21 & -0.06 & 0.34 & 7.39 & 0.24\\
Amazon & 75.99 & 75.89 & 60.12 & 51.12 & 75.38 & 0.71 & 0.09 & 0.16 & 0.09\\
Brain & 67.94 & 67.80 & 56.34 & 61.13 & 67.26 & 0.00 & 0.24 & 0.19 & -0.71\\
DBLP & 85.17 & 78.41 & 72.67 & 81.90 & 80.10 & 0.71 & -0.02 & 1.36 & -1.34\\
Cora & 87.26 & 72.45 & 56.63 & 50.00 & 86.70 & 0.53 & 0.07 & 0.00 & 14.38\\
Stack-E & 84.31 & 77.63 & 75.25 & 58.46 & 83.32 & 1.41 & 0.12 & 0.00 & 5.85\\
Stack-U & 82.42 & 77.94 & 75.82 & 57.65 & 81.90 & 0.96 & 0.01 & -0.05 & 3.76\\
WeiboTech & 94.57 & 89.18 & 90.49 & 90.04 & 88.72 & 0.52 & 0.73 & 1.50 & 0.07\\
Enron & 96.21 & 91.25 & 92.47 & 91.55 & 94.96 & -0.23 & 0.24 & 0.45 & 0.65\\
GDELT & 94.54 & 91.24 & 92.84 & 91.83 & 92.43 & 0.06 & 1.58 & 0.10 & 0.02\\
TemFin & 89.22 & 78.77 & 82.29 & 88.84 & 82.04 & -0.09 & 0.46 & 0.80 & 0.00\\
Wikipedia & 99.26 & 97.17 & 97.10 & 98.01 & 97.56 & 0.14 & 0.09 & 0.18 & 0.04\\
ICEWS1819 & 98.35 & 92.95 & 93.56 & 96.80 & 97.58 & 0.08 & 0.24 & 0.17 & 0.47\\\bottomrule\end{tabular*}\end{center}

\subsection*{Transductive Feature Comparisons}
\begin{center}\small
\setlength{\tabcolsep}{2pt}\begin{tabular*}{\linewidth}{@{\extracolsep{\fill}}lrrrrrrrrr@{}}\toprule
Graph & All & Only A & Only B & Only C & Only D & Drop A & Drop B & Drop C & Drop D\\\midrule
ML1M & 91.91 & 79.02 & 53.04 & 87.35 & 71.65 & 1.62 & 2.08 & 7.79 & 0.09\\
MOOC & 95.31 & 83.78 & 78.69 & 93.25 & 78.35 & 0.14 & 0.42 & 7.51 & 0.31\\
Amazon & 82.73 & 82.61 & 58.03 & 50.91 & 81.79 & 1.07 & -0.14 & 0.02 & 0.12\\
Brain & 70.10 & 69.86 & 57.74 & 62.38 & 69.29 & 0.32 & 0.30 & 0.22 & -0.34\\
DBLP & 87.63 & 82.38 & 73.76 & 83.60 & 81.87 & 1.82 & -0.21 & 1.07 & -1.42\\
Cora & 93.67 & 86.50 & 55.10 & 50.00 & 92.86 & 0.70 & -0.03 & 0.00 & 7.05\\
Stack-E & 96.72 & 95.10 & 94.04 & 59.63 & 96.43 & 0.36 & 0.03 & 0.00 & 1.42\\
Stack-U & 95.75 & 94.53 & 91.78 & 58.36 & 95.52 & 0.32 & 0.03 & -0.01 & 0.98\\
WeiboTech & 98.39 & 96.30 & 93.56 & 92.77 & 96.25 & 0.26 & 0.15 & 0.62 & 0.06\\
Enron & 98.67 & 96.69 & 95.39 & 92.72 & 97.96 & 0.13 & 0.08 & 0.21 & 0.34\\
GDELT & 97.44 & 95.83 & 95.75 & 96.00 & 96.52 & 0.04 & 0.69 & 0.05 & 0.04\\
TemFin & 93.92 & 88.44 & 86.58 & 93.53 & 89.23 & 0.05 & 0.32 & 0.40 & 0.01\\
Wikipedia & 99.47 & 98.08 & 97.28 & 98.32 & 98.22 & 0.09 & 0.04 & 0.14 & 0.01\\
ICEWS1819 & 99.34 & 97.07 & 95.90 & 97.93 & 99.07 & 0.04 & 0.07 & 0.07 & 0.23\\\bottomrule\end{tabular*}\end{center}

\subsection*{Model Comparisons}
For each seed we average over the 14 graphs before computing the sample standard deviation across seeds. The two final controls distinguish removing matching from removing correction.
\begin{center}\small
\setlength{\tabcolsep}{2pt}\begin{tabular*}{\linewidth}{@{\extracolsep{\fill}}lrrrr@{}}\toprule
Variant & Ind. AP & Ind. AUC & Trans. AP & Trans. AUC\\\midrule
Detailed tree & 88.72$\pm$0.12 & 87.37$\pm$0.08 & 92.93$\pm$0.02 & 92.46$\pm$0.03\\
Compact CfC & 87.77$\pm$0.19 & 86.58$\pm$0.15 & 92.47$\pm$0.04 & 92.13$\pm$0.03\\
Equal weights & 88.91$\pm$0.13 & 87.65$\pm$0.07 & 93.20$\pm$0.02 & 92.79$\pm$0.02\\
Base & 89.22$\pm$0.04 & 87.98$\pm$0.02 & 93.29$\pm$0.00 & 92.89$\pm$0.01\\
Base with matching & 89.66$\pm$0.05 & 88.49$\pm$0.02 & 93.41$\pm$0.02 & 92.99$\pm$0.03\\
No matching, with correction & 89.23$\pm$0.05 & 87.99$\pm$0.02 & 93.29$\pm$0.01 & 92.88$\pm$0.01\\
LightTGL & 89.68$\pm$0.06 & 88.52$\pm$0.02 & 93.40$\pm$0.02 & 92.99$\pm$0.03\\\bottomrule\end{tabular*}\end{center}

\paragraph{Inductive AP by predictor.}
Tree and CfC use the detailed and compact views respectively, and Base combines them. No matching retains score correction, refitted after removing both matching branches; Gain is full AP minus no-matching AP, in points.
\begin{center}\small
\setlength{\tabcolsep}{2pt}\begin{tabular*}{\linewidth}{@{\extracolsep{\fill}}lrrrrrr@{}}\toprule
Graph & Tree & CfC & Base & No matching & Full & Gain\\\midrule
ML1M & 91.55 & 85.05 & 91.57 & 91.57 & 91.57 & 0.000\\
MOOC & 95.28 & 94.99 & 95.46 & 95.51 & 95.51 & 0.000\\
Amazon & 75.99 & 77.76 & 77.90 & 77.90 & 77.90 & 0.000\\
Brain & 67.94 & 69.72 & 69.89 & 69.89 & 69.89 & 0.000\\
DBLP & 85.17 & 88.07 & 88.01 & 88.01 & 87.86 & -0.150\\
Cora & 87.26 & 85.81 & 87.31 & 87.31 & 89.64 & 2.329\\
Stack-E & 84.31 & 79.26 & 84.31 & 84.34 & 86.44 & 2.101\\
Stack-U & 82.42 & 77.96 & 82.37 & 82.40 & 84.27 & 1.861\\
WeiboTech & 94.57 & 94.06 & 94.64 & 94.65 & 94.65 & 0.000\\
Enron & 96.21 & 95.62 & 96.20 & 96.18 & 96.35 & 0.166\\
GDELT & 94.54 & 94.37 & 94.56 & 94.56 & 94.56 & 0.000\\
TemFin & 89.22 & 88.92 & 89.20 & 89.20 & 89.20 & 0.000\\
Wikipedia & 99.26 & 99.15 & 99.27 & 99.27 & 99.27 & 0.000\\
ICEWS1819 & 98.35 & 98.03 & 98.36 & 98.36 & 98.36 & 0.000\\\bottomrule\end{tabular*}\end{center}

\paragraph{Feature dimensions.}
Ranges indicate variation across the three training masks. In each run the four family sizes sum to the detailed dimension, while the compact view always selects 81 activity, 24 pair, eight indirect, and nine attribute columns by identity.
\begin{center}\small
\setlength{\tabcolsep}{2pt}\begin{tabular*}{\linewidth}{@{\extracolsep{\fill}}lrrrrr@{}}\toprule
Graph & Detailed & Activity & Pair & Indirect & Attributes\\\midrule
ML1M & 423 & 140 & 27 & 16 & 240\\
MOOC & 238 & 140 & 27 & 16 & 55\\
Amazon & 617 & 140 & 27 & 16 & 434\\
Brain & 334 & 140 & 27 & 16 & 151\\
DBLP & 400--406 & 134--140 & 27 & 16 & 223\\
Cora & 617 & 140 & 27 & 16 & 434\\
Stack-E & 617 & 140 & 27 & 16 & 434\\
Stack-U & 611--617 & 134--140 & 27 & 16 & 434\\
WeiboTech & 611--617 & 134--140 & 27 & 16 & 434\\
Enron & 611--617 & 134--140 & 27 & 16 & 434\\
GDELT & 617 & 140 & 27 & 16 & 434\\
TemFin & 406 & 140 & 27 & 16 & 223\\
Wikipedia & 400--406 & 134--140 & 27 & 16 & 223\\
ICEWS1819 & 611 & 134 & 27 & 16 & 434\\\bottomrule\end{tabular*}\end{center}

\renewcommand{\arraystretch}{0.90}

\section{Timing and Memory}\label{app:cost}
All times are seconds for the first seed. The first table compares LightTGL's theoretical parallel critical-path time---running the two CPU base learners (detailed tree, compact CfC) and two GPU matching branches (source preference, neighbor attribute) concurrently after feature construction, and the two test evaluations concurrently after test feature construction---against archived first-seed DyGFormer training, validation, and testing times on the same 14 graphs. Ratio gives DyGFormer divided by LightTGL parallel minimum; the summary rows report equal-weight means (with aggregate total-time ratio) and medians. RAM and GPU columns report maximum recorded process RAM and framework GPU allocation across stages in GiB.
\begin{center}\small
\setlength{\tabcolsep}{3pt}\begin{tabular*}{\linewidth}{@{\extracolsep{\fill}}lrrrrr@{}}\toprule
Graph & Parallel min (s) & DyGFormer (s) & Ratio & RAM (GiB) & GPU (GiB)\\\midrule
ML1M & 417.59 & 13348.55 & 31.97$\times$ & 6.41 & 2.66\\
MOOC & 221.52 & 25944.83 & 117.12$\times$ & 2.17 & 0.49\\
Amazon & 17.37 & 224.86 & 12.95$\times$ & 1.49 & 0.09\\
Brain & 74.87 & 13751.03 & 183.67$\times$ & 2.54 & 0.78\\
DBLP & 25.63 & 1194.22 & 46.60$\times$ & 1.52 & 0.24\\
Cora & 38.19 & 4525.05 & 118.50$\times$ & 2.48 & 0.48\\
Stack-E & 340.10 & 37636.15 & 110.66$\times$ & 10.39 & 4.87\\
Stack-U & 428.65 & 59618.14 & 139.08$\times$ & 12.56 & 5.93\\
WeiboTech & 115.30 & 2806.21 & 24.34$\times$ & 1.70 & 0.38\\
Enron & 217.66 & 10794.68 & 49.59$\times$ & 7.78 & 2.43\\
GDELT & 473.99 & 26549.97 & 56.01$\times$ & 10.48 & 4.43\\
TemFin & 214.58 & 18080.81 & 84.26$\times$ & 5.13 & 1.64\\
Wikipedia & 99.15 & 4675.01 & 47.15$\times$ & 1.95 & 0.26\\
ICEWS1819 & 348.72 & 17430.66 & 49.99$\times$ & 12.57 & 3.52\\
\midrule
Mean / Agg. & 216.67 & 16898.58 & 77.99$\times$ & 5.66 & 2.01\\
Median & 216.12 & 13549.79 & 53.00$\times$ & 3.84 & 1.21\\\bottomrule\end{tabular*}\end{center}

\paragraph{Per-stage breakdown and theoretical full-serial upper bound.}
The second table reports individual stage durations---training/validation feature construction (Feat), detailed tree (Tree), compact CfC (CfC), source-preference branch (Pref), neighbor-attribute branch (Attr), validation selection (Val), and test feature construction plus both test passes (Test)---together with their sequential sum as a theoretical full-serial upper bound (no speedup ratio is computed for the serial upper bound).
\begin{center}\small
\setlength{\tabcolsep}{2pt}\begin{tabular*}{\linewidth}{@{\extracolsep{\fill}}lrrrrrrrr@{}}\toprule
Graph & Feat & Tree & CfC & Pref & Attr & Val & Test & Serial upper\\\midrule
ML1M & 181.13 & 119.82 & 52.63 & 7.79 & 99.31 & 1.61 & 118.21 & 580.50\\
MOOC & 99.36 & 31.38 & 22.90 & 3.26 & 0.00 & 0.82 & 91.56 & 249.29\\
Amazon & 8.04 & 1.59 & 1.21 & 1.04 & 0.00 & 1.07 & 6.72 & 19.68\\
Brain & 29.65 & 19.76 & 14.74 & 3.17 & 31.61 & 0.69 & 13.72 & 113.33\\
DBLP & 14.00 & 5.39 & 2.74 & 2.10 & 6.28 & 0.63 & 4.83 & 35.97\\
Cora & 14.73 & 15.11 & 6.53 & 1.71 & 14.67 & 0.85 & 8.02 & 61.62\\
Stack-E & 69.77 & 220.51 & 30.58 & 10.17 & 91.54 & 2.93 & 54.05 & 479.55\\
Stack-U & 90.47 & 277.15 & 49.19 & 12.62 & 133.49 & 2.88 & 66.18 & 631.98\\
WeiboTech & 56.50 & 12.88 & 1.45 & 1.52 & 5.93 & 1.16 & 45.28 & 124.71\\
Enron & 51.17 & 132.38 & 12.03 & 6.13 & 40.69 & 1.04 & 36.06 & 279.49\\
GDELT & 108.45 & 294.09 & 74.42 & 10.69 & 61.01 & 1.99 & 73.15 & 623.81\\
TemFin & 71.49 & 102.07 & 34.55 & 8.76 & 0.00 & 0.78 & 43.13 & 260.77\\
Wikipedia & 44.22 & 20.72 & 7.45 & 2.36 & 0.00 & 1.12 & 33.73 & 109.61\\
ICEWS1819 & 85.89 & 211.97 & 14.41 & 8.38 & 81.21 & 1.12 & 52.94 & 455.92\\
\midrule
Mean & 66.06 & 104.63 & 23.20 & 5.69 & 40.41 & 1.34 & 46.26 & 287.59\\
Median & 63.14 & 66.72 & 14.57 & 4.70 & 23.14 & 1.10 & 44.20 & 255.03\\\bottomrule\end{tabular*}\end{center}

\paragraph{Accounting for reuse.}
The LightTGL timing records cover numerical inputs through scoring and exclude data acquisition, independent equivalence checks, and job dispatch. On Cora and the two Stack graphs we reuse earlier verified equivalent feature, validation, and inference timings, while the other eleven use reconstructed features and replayed predictions. Different stages can come from different runs and machine loads; a zero attribute time indicates a skipped computation, whereas a fitted branch whose contribution was later set to zero still contributes its measured time. Archived DyGFormer times were recorded under separate hardware environments and do not consistently include preprocessing, so the Ratio column compares our complete parallel critical-path time against partial archived DyGFormer time across recorded implementations rather than a single-machine microbenchmark (the controlled DyGFormer input-caching check is reported in Section~\ref{sec:reuse}).

\end{document}